\ifdefined\pdfsuppresswarningpagegroup\pdfsuppresswarningpagegroup=1\relax\fi
\ifdefined\pdfminorversion\pdfminorversion=7\relax\fi
\documentclass[]{ailab}
\usepackage{amsmath}
\usepackage{float}
\setcitestyle{square,comma,numbers,sort&compress}
\definecolor{darkblue}{rgb}{0,0,0.5}
\hypersetup{colorlinks=true,citecolor=darkblue,linkcolor=darkblue,urlcolor=darkblue,
  pdftitle={Endless-Harness: Parallel Context Management and On-Demand Skill Routing for Long-Horizon Agents}}
\newcommand{\lead}[1]{\par\noindent\textbf{#1}\enspace}
\title{Endless-Harness:\\[-1pt]{\large Parallel Context Management and On-Demand Skill Routing for Long-Horizon Agents}}
\renewcommand{\authorformat}[2][]{{\small\sffamily\bfseries\mbox{#2$^{#1}$}}}
\author[1,2,*]{Yan Wang}
\author[1]{Guo Chen}
\author[1]{Yijun Lu}
\author[1]{Yichen Xiong}
\author[1]{Ziyue Wang}
\author[1]{Yifu Xu}
\author[1]{Linfeng Zhang}
\author[1]{Siheng Chen}
\affiliation[1]{Endless Frontier}
\affiliation[2]{Independent Researcher}
\email{yanwang.branden@gmail.com}
\metadata[Type]{Technical report}
\date{December 2026}
\metadata[Plugin repository]{\href{https://github.com/endless-frontic/endless-plugins}{github.com/endless-frontic/endless-plugins}}
\abstract{
An agent may realize that an observation matters only after it has disappeared from context. We introduce Endless-Context-Manager, a DeepSeek Harness (DSH) plugin that delegates memory management to a long-lived subagent. While the main agent works, the Context Manager records findings, tracks which claims the evidence supports, and can flag reasoning errors. It frees space by summarizing selected passages while keeping the originals accessible. We also release Skill Router, which lets the main agent load specialized procedures as the task evolves. Across four long-horizon benchmarks in mathematics, physics, and theoretical computer science, mean relative gains over standard DSH with DeepSeek-V4.1-Flash are 11.6\% with the Context Manager, 8.9\% with skills, and 11.8\% with both.
}
\headercontent{\textsuperscript{*} Yan Wang completed this study as a Technical Advisor at Endless Frontier.}

\begin{document}
\thispagestyle{firstheader}
\maketitle

\section*{Introduction}
Consider an agent modeling heat flow through a rod. Early in the task, it establishes that one end is insulated. Many steps later, it must check its analytical solution against a simulation. If it imposes a fixed temperature at that end, it will test a different problem. A useful check requires both the original boundary condition and a numerical method that respects it.

As the conversation fills the context window, agents often rely on memory tools and automatic compaction~\cite{memorytool,claudecode}. Writing notes interrupts the main agent's work and asks it to anticipate which details it will need later. A detail it overlooks may disappear when the harness summarizes the history. Keeping a long record verbatim in a generated summary is expensive. If the agent needs 32K tokens of exact evidence, copying those passages alone requires decoding at least 32K tokens.

We delegate this work to the \textbf{Context Manager}, a subagent that runs alongside the main agent. It reads messages and tool results, records findings, tracks claims as evidence changes, and can offer advice when it spots an error. Drawing on Free() and the Pensieve Paradigm~\cite{free,statelm}, it selects redundant passages for pruning. The harness leaves the rest of the history in place and links each replacement to its original. This lets the agent keep an exact derivation without having to generate it again.

We also introduce \textbf{Skill Router} for steps that call for a new method. In the heat flow example, the agent can wait until it has an analytical solution before loading a procedure for numerical verification. The router supplies a catalog drawn from a library of 41 skill cards. The main agent decides which cards to load at the outset and which to consult later.

We evaluate on four benchmarks that exemplify long-horizon work in mathematics, physics, and theoretical computer science. The Context Manager improves on standard DSH on all four. The mean relative gains are 11.6\% with the Context Manager, 8.9\% with skills, and 11.8\% with both (Table~\ref{tab:results}).

\section{Context Manager}
\begin{figure}[H]
  \centering
  \includegraphics[width=.87\linewidth]{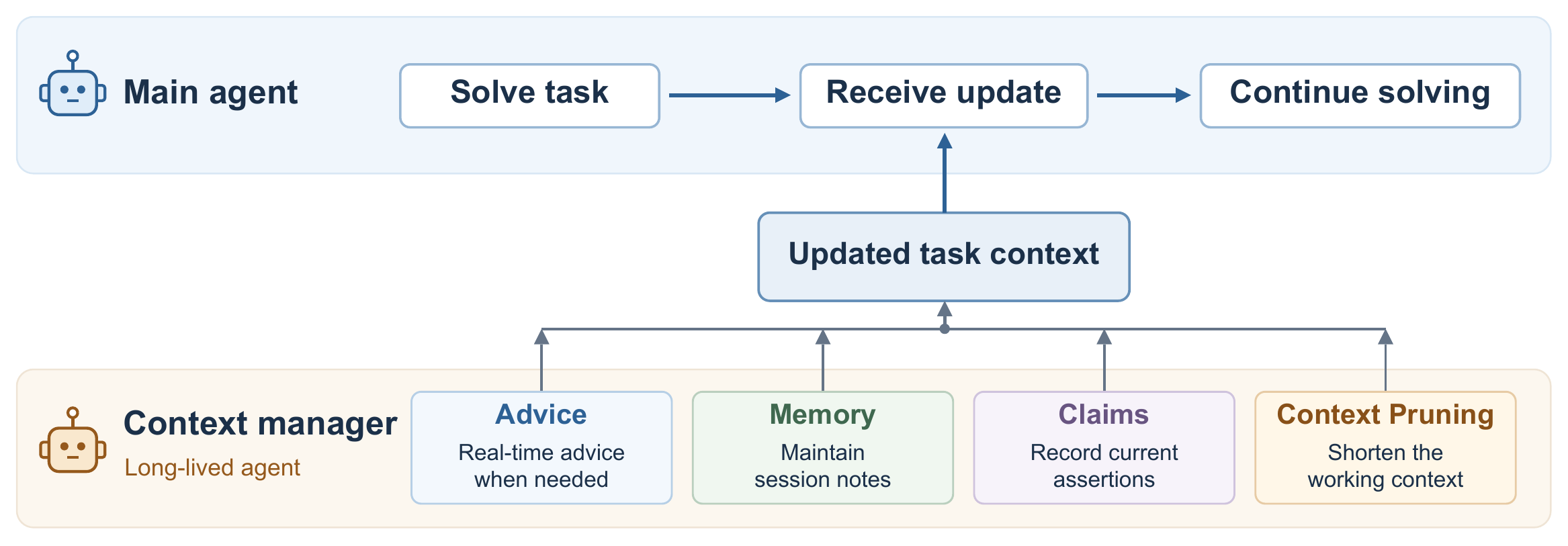}
  \caption{The main agent continues solving the task while the Context Manager checks its reasoning, updates notes, and selects passages to prune. These updates reach the main agent at different times.}\label{fig:runtime}
\end{figure}

Suppose the main agent is about to invert a matrix \(A\), although the problem allows \(A=0\). A warning can change the very next step. The reason the step fails may also matter much later, when the agent returns to the proof. The Context Manager handles these needs separately. It can send a short reminder immediately and keep a record of the failed assumption for later use (Figure~\ref{fig:runtime}).

\subsection{Background agent}
Each session has a long-lived Context Manager. It observes the main agent's messages and tool results. The main agent does not need to issue a tool call to start a check or save a finding.

\lead{Advice.} By default, the manager checks the current line of reasoning every eight steps. It reads up to 30 recent messages and tool results, subject to a 24,000-byte limit. If it finds evidence that warrants a change of course, it can suggest a next step. The harness filters repeated suggestions and appends the reminder to the next model request as a user-role message. In the matrix example, the reminder could read as follows, with metadata omitted.
{\small
\begin{verbatim}
<system-reminder>
<context_manager_advice>
evidence: The problem allows the zero matrix.
advice:   Check the case A = 0 before taking an inverse.
</context_manager_advice>
</system-reminder>
\end{verbatim}
}
\lead{Memory and claims.} A memory note records a finding worth reusing. A claim note records an assertion whose status may change. In this example, the admissibility of the zero matrix is a fact about the problem. It invalidates the claim that every admissible matrix is invertible. The following excerpt illustrates how the two entries appear in the note index.
{\small
\begin{verbatim}
<context_manager_catalog>
Note directory: .sciagent/memory/example-session/
- Admissible case [memory/verified] -- A = 0 is allowed. (id: zero)
- Every admissible A is invertible [claim/invalidated] -- A = 0 is singular. (id: inv)
</context_manager_catalog>
\end{verbatim}
}
The manager can revise the Markdown notes once the active history has grown by one eighth of the context window since its last note update. It keeps a separate claim log on disk. The main agent sees a bounded index in the prompt prefix and can open \texttt{<id>.md} in the listed directory to read a full note.

\subsection{Context Pruning}\label{sec:pruning}
\begin{figure}[H]
  \centering
  \includegraphics[width=.98\linewidth]{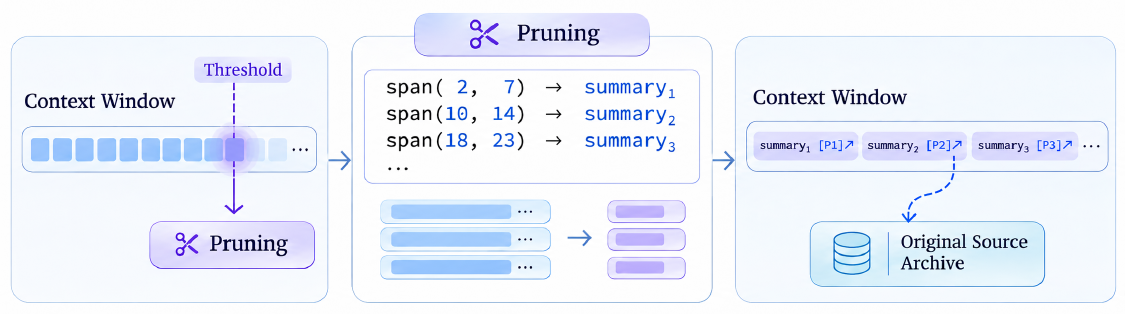}
  \caption{One pruning pass shortens three spans. The agent can follow P2 to recover messages 10--14 verbatim.}\label{fig:pruning}
\end{figure}

A search may produce pages of output and a single useful counterexample. The manager can preserve that counterexample verbatim and summarize the surrounding search (Figure~\ref{fig:pruning}).

\lead{When to prune.} Pruning starts when new history since the last checkpoint fills 25\% of the window or active history fills 70\%. Both counts exclude the system prefix and note index. The main agent keeps working unless occupancy reaches 78\%, when the harness may delay the next request for pruning to finish.

\lead{What to keep.} For each span, the manager specifies the first and last message indices, a summary, and any evidence to keep verbatim. The harness protects user instructions and the newest quarter of messages, keeps tool calls with their results, and rejects overlapping edits or replacements that save no space.

After all tool calls return, the harness checks that the spans are still contiguous, archives the originals, and applies the edits before the next request. Protected evidence stays visible alongside each summary.

\subsection{KV Cache Management}
Consecutive requests often begin with the same text. The model can reuse the attention keys and values (KV cache) it has already computed for that shared prefix. Appending advice leaves the prefix intact. Changing the note index near the start of the request requires recomputing the history that follows it.

\begin{figure}[H]
  \centering
  \includegraphics[width=.88\linewidth]{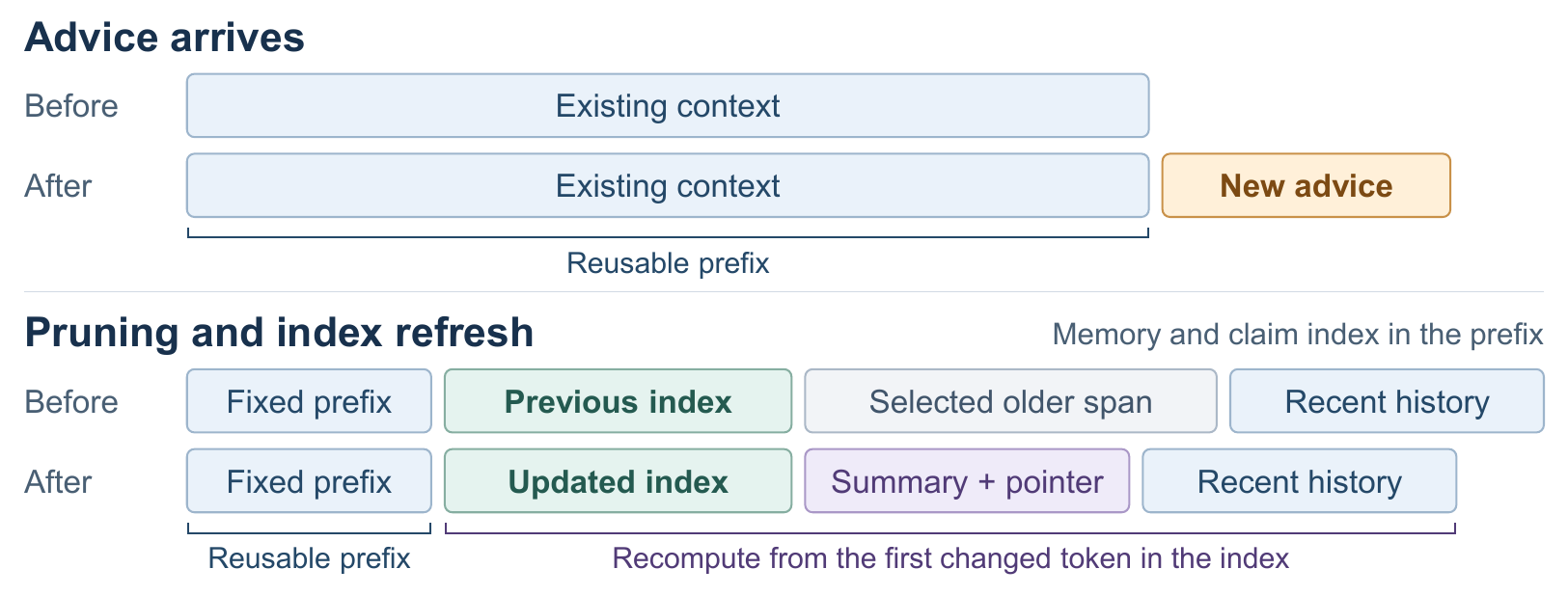}
  \caption{Advice preserves the existing prefix. The lower panel shows a checkpoint at which the index and history change together.}\label{fig:kv-cache}
\end{figure}

The manager writes note edits to disk in batches. The harness checks for a revised index before the next step and can refresh it together with a pruning pass (Figure~\ref{fig:kv-cache}). A note update can also change the index between passes. In either case, the cache remains reusable up to the first changed token.

\section{Skill Router}
The Context Manager tracks what the agent has established. Skill cards help it decide how to proceed. Each Markdown card describes when to use a method, how to apply it, and what to check before submission.

\subsection{Selecting a skill}\label{sec:select}
At the start of a task, the plugin supplies routing instructions and a catalog of eligible cards. For example, a closed-book task excludes cards that require external sources. The instructions ask the agent to identify what it must deliver. An exact value may require matching upper and lower bounds, while an explicit construction calls for a candidate and a check of each constraint.

\begin{figure}[H]
  \centering
  \includegraphics[width=.93\linewidth]{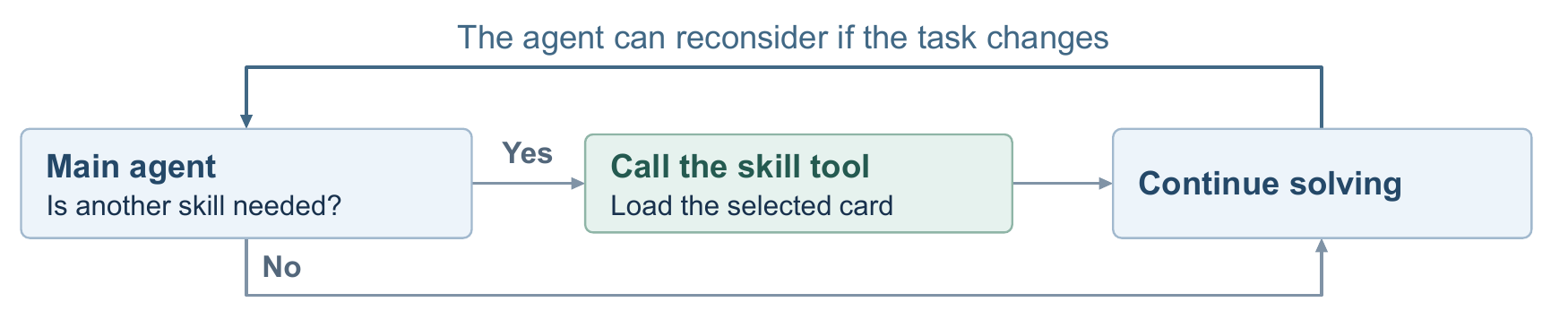}
  \caption{The main agent can reconsider which skills to load at any stage of the task.}\label{fig:skill-router}
\end{figure}

When the next step is clear, the main agent can proceed directly. Otherwise it can search card descriptions and call the \texttt{skill} tool to load a selected procedure. A change in the user's request or a new subproblem can prompt another choice (Figure~\ref{fig:skill-router}).

\lead{A routing example.} ArxivMath 0926 problem~32 asks for the largest chromatic number in a class of graphs. In the combined run, the main agent searched the catalog for methods related to the chromatic number of a union of two planar graphs. It loaded \texttt{research-math-solver} and then \texttt{graph-certificates}. The first card covers exact answers and independent checks. The second distinguishes a witness that attains a value from an exhaustive search that rules out larger values. Section~\ref{sec:results} examines the resulting argument.

\subsection{Skill library}
The general library contains 41 cards, including the router. We curated existing procedures and refined others through recursive self-improvement (RSI). The public package includes 34 cards, with seven available separately. Table~\ref{tab:skill-library} also lists the dedicated research card used on PRL-Bench.

\lead{Refining the router.} We use failed runs to decide which instructions to revise. An earlier router asked the agent to load \texttt{claim-falsification} for proof tasks. In several failed BrokenArXiv runs, the agent tried to prove a false statement. The routing instructions were still present in its context, but the load logs showed that it had never opened the card.

We moved three checks into the initial routing instructions. The agent should state the negation of the claim, test candidate counterexamples against every hypothesis, and identify any gap left in the proof. We replayed earlier requests and new examples to verify that these checks reached the agent before its first step. This revision makes the checks available even when the agent proceeds without a tool call.

\begin{table}[H]
\centering
\caption{Skill cards by category. Asterisks mark the seven optional cards. The public router is named \texttt{endless-skill-router}.}\label{tab:skill-library}
\small
\linespread{0.98}\selectfont\begin{tabular}{@{}p{.21\linewidth}@{\hspace{.02\linewidth}}>{\raggedright\arraybackslash}p{.76\linewidth}@{}}
\toprule
Category (count) & Skill card identifiers \\
\midrule
Mathematics (10) & \texttt{additive-combinatorics-and-difference-bases}, \texttt{closed-form-discovery}, \texttt{construction-and-search}, \texttt{exact-operator-algebra}\textsuperscript{*}, \texttt{extremal-construction}, \texttt{graph-certificates}\textsuperscript{*}, \texttt{interval-verification}\textsuperscript{*}, \texttt{knot-invariants}\textsuperscript{*}, \texttt{proof-construction}\textsuperscript{*}, \texttt{research-math-solver} \\
\addlinespace[1pt]
Physics (13) & \texttt{long-horizon-physics}, \texttt{physics-computational-verification}\textsuperscript{*}, \texttt{physics-derivation-ledger}, \texttt{physics-model-selection}, \texttt{physics-numerics-assertions}, \texttt{prl-bench-researcher}, \texttt{qft-and-amplitudes}, \texttt{quantum-and-manybody-computation}, \texttt{quantum-information-and-channels}, \texttt{qutip}, \texttt{statistical-and-astrophysics}, \texttt{theoretical-physics-checks}\textsuperscript{*}, \texttt{units-uncertainty} \\
\addlinespace[1pt]
Shared methods (12) & \texttt{bayesian-modeling}, \texttt{claim-calibration}, \texttt{claim-falsification}, \texttt{graph-coding-geometry-search}, \texttt{high-precision-numerics}, \texttt{long-horizon-research-loop}, \texttt{number-theory-and-algebra-computation}, \texttt{paper-and-literature-mining}, \texttt{probe-and-refine}, \texttt{reproducibility-artifacts}, \texttt{special-functions-and-asymptotics}, \texttt{symbolic-computation} \\
\addlinespace[1pt]
Lean (3) & \texttt{lean-physics-repair}, \texttt{lean-proof}, \texttt{lean-statement-audit} \\
\addlinespace[1pt]
Skill development (2) & \texttt{skill-authoring}, \texttt{skill-evolution} \\
\addlinespace[1pt]
Fallback (1) & \texttt{generic-research} \\
\addlinespace[1pt]
Router (1) & \texttt{rsi-skill-router} \\
\bottomrule
\end{tabular}
\end{table}

\section{Evaluation}

\subsection{Experimental setup}
We compare four DeepSeek-V4.1-Flash configurations. \textbf{DSH} uses native compaction. \textbf{Ours-Memory} enables the Context Manager. \textbf{Ours-Skill} uses on-demand routing except on PRL-Bench. \textbf{Ours-Mem \& Skill} combines both plugins. Enabling both automatically turns off direct advice to the main agent while retaining note taking, claim tracking, and pruning.

Each configuration receives the full task set. Each task starts in a fresh session at maximum reasoning effort. On both MathArena benchmarks, \texttt{deepseek-v4.1-flash-1017} judges only the final answer~\cite{matharena}.

\lead{BrokenArXiv 0926.} The solver has two hours per problem to prove a false statement. The judge sees both the false and original true statements and awards 0 to 3 points, with partial credit for valid progress and explicit proof gaps. We report the percentage of 159 points earned across 53 problems.

\lead{ArxivMath 0926.} The solver has twelve hours per problem. We report accuracy on 53 problems drawn from September 2026 papers. The judge compares each answer with a reference.

\lead{TCSExam construction.} Each of 20 Lean tasks allows twelve hours. We average the official verifiers' raw rewards over graded tasks. Matching the reference earns 1, and better constructions can score higher~\cite{tcsexam}.

\lead{PRL-Bench.} The 60 physics tasks contain 215 subtasks~\cite{prlbench}. The solver has two hours per task to submit a report with supporting evidence. Both skill configurations preload \texttt{prl-bench-researcher}. We use the same judge as on MathArena, with high reasoning effort, one vote, and a 15-minute limit. We average the fraction of rubric items satisfied over graded tasks, including zeros.

\lead{Timeouts and retries.} We retry recoverable setup failures and failed grading of on-time submissions. Each MathArena grading pass allows up to three model calls. On MathArena and TCSExam, a timeout without a submission receives no score or automatic retry. We exclude ungraded attempts and count at most one score per task and configuration.

\subsection{Results}\label{sec:results}

\begin{table}[H]
\centering
\caption{Scores, estimated cost per task in CNY, and recorded tokens per task in millions (uncached input / output / cached input). Bold marks the highest reported score on each benchmark. The Ours-Mem \& Skill score on TCSExam covers 17 of 20 tasks.}\label{tab:results}
\small
\begin{tabular*}{\linewidth}{@{\extracolsep{\fill}}llrrr@{}}
\toprule
Benchmark & Harness & Score & Cost (CNY) & In / Out / Cached (M)\\
\midrule
BrokenArXiv 0926 & DSH & 49.69\% & 1.543 & 0.151 / 0.142 / 2.592\\
 & Ours-Memory & 55.28\% & 1.800 & 0.184 / 0.165 / 2.870\\
 & Ours-Skill & 59.71\% & 1.701 & 0.175 / 0.149 / 3.943\\
 & Ours-Mem \& Skill & \textbf{65.41\%} & 1.577 & 0.111 / 0.156 / 2.650\\
\addlinespace
ArxivMath 0926 & DSH & 45.28\% & 2.213 & 0.255 / 0.184 / 5.719\\
 & Ours-Memory & \textbf{54.0}\% & 2.159 & 0.242 / 0.185 / 4.893\\
 & Ours-Skill & 49.05\% & 2.645 & 0.336 / 0.205 / 8.249\\
 & Ours-Mem \& Skill & 45.28\% & 2.832 & 0.288 / 0.221 / 12.297\\
\addlinespace
TCSExam construction & DSH & 0.8013 & 7.304 & 1.009 / 0.338 / 64.638\\
 & Ours-Memory & \textbf{0.8991} & 7.579 & 1.575 / 0.397 / 31.283\\
 & Ours-Skill & 0.8221 & 12.5 & 3.113 / 0.417 / 73.395\\
 & Ours-Mem \& Skill & 0.8739 & 9.508 & 1.236 / 0.537 / 68.385\\
\addlinespace
PRL-Bench & DSH & 83.40\% & 3.127 & 0.080 / 0.231 / 27.937\\
 & Ours-Memory & 86.49\% & 4.909 & 0.594 / 0.373 / 18.469\\
 & Ours-Skill & 87.32\% & 3.012 & 0.074 / 0.237 / 24.217\\
 & Ours-Mem \& Skill & \textbf{88.85\%} & 4.295 & 0.502 / 0.279 / 26.564\\
\bottomrule
\end{tabular*}
\end{table}

\lead{Where do the gains come from?} Ours-Memory improves on DSH across all four benchmarks. It achieves the highest accuracy on ArxivMath 0926 (54.0\%) and the highest mean reward on TCSExam (0.8991). Ours-Mem \& Skill leads on BrokenArXiv 0926 (65.41\%) and PRL-Bench (88.85\%), scores 0.8739 on TCSExam, and matches DSH on ArxivMath with 24 of 53 problems solved (45.28\%).

We compute the relative change from DSH separately for each benchmark and average the four changes with equal weight. The gains are 11.6\% for Ours-Memory, 8.9\% for Ours-Skill, and 11.8\% for Ours-Mem \& Skill. The similar averages for the two memory configurations hide a reversal on the mathematics benchmarks. The combined configuration gains the most over DSH on BrokenArXiv 0926, where identifying a proof gap can earn credit. Ours-Memory gains the most on ArxivMath, where only a correct final answer earns credit.

\lead{Recognizing a gap in a proof.} On BrokenArXiv 0926, the combined configuration earns 104 of 159 points. Six responses received three points, 43 received two, and four received zero. Most of the credit therefore comes from partial answers. On problem~44, for example, the agent proved the converse and handled special cases, but it could not justify the remaining step in the forward direction. It stated that gap explicitly and earned two points. The score of 65.41\% thus includes substantial credit for identifying the limits of an argument.

\lead{What a search establishes.} On the graph problem in Section~\ref{sec:select}, the agent used the complete graph \(K_8\) to argue for a lower bound of eight. Several checks for a graph requiring nine colors returned \texttt{unknown}, yet the final answer claimed that an exhaustive search had ruled out nine. The reference answer is nine.

\lead{Did the uncertainty survive?} We examined the last note index available to the main agent in each run. On problem~44 the index recorded the unresolved step in the general K\"ahler case, and the final answer identified the same gap. On problem~32 the index still described the exact maximum as unresolved and noted that a check on a 17-vertex candidate had timed out. A later check also returned \texttt{unknown}. In this case the uncertainty survived in memory but disappeared from the conclusion.

\clearpage
\subsection{Cost and limitations}
We estimate cost from recorded token use at DeepSeek's peak rates~\cite{dsprice}. Across the four benchmarks, estimated cost per task rises by 18.7\% for Ours-Memory, 24.3\% for Ours-Skill, and 24.4\% for Ours-Mem \& Skill relative to DSH, weighting each benchmark equally. The largest cost increase for Ours-Memory occurs on PRL-Bench, where both uncached input and output grow. Missing background usage can understate the increase. Only 31 of 57 graded Ours-Memory tasks on PRL-Bench have complete usage logs.

\lead{Scope of the comparison.} The graded subsets can differ across configurations. We used failures on BrokenArXiv to refine the routing instructions during development. On PRL-Bench we fixed the choice of skill in advance. The comparisons therefore describe the configurations in Table~\ref{tab:results}. Isolating the effect of routing would require comparing the same cards under fixed and on-demand selection with advice held constant.

\section{Conclusion}
The Context Manager lets the main agent continue solving a task while a separate agent records evidence and decides which parts of the history to shorten. It improves on standard DSH across all four benchmarks. The two cases above point to a further question for long-horizon agents. When the final answer makes a stronger claim than the last recorded evidence supports, what new observation justifies that change? A useful next step is to check for such evidence before submission, especially when the record ends in a timeout or an unresolved proof obligation.

\appendix
\section{Enabling the Endless plugins in DSH}\label{app:install}
Both plugins are DSH bundles published on npm and listed in the Endless plugin index. Use DSH \texttt{0.2.1-rc.5} or later in the \texttt{0.2} series and Node.js \texttt{24.9} or later. We recommend installing from the index.

\begin{enumerate}
\item Open \textbf{Plugins}. Under \textbf{Experimental plugins}, turn on \textbf{Custom plugin indexes}. The \textbf{Discover} tab appears next to \textbf{Installed}.
\item Open \textbf{Discover}, choose \textbf{Add index source}, paste the following URL, and save it.\\
\url{https://endless-frontic.github.io/endless-plugins/market-index.json}
\item Search for \textbf{Endless Context Manager} or \textbf{Skill Router}. Open each plugin you want to use and click \textbf{Install}. The Context Manager starts automatically.
\item To enable Skill Router, open \textbf{Endless skills} in the sidebar and turn on \textbf{Self-organizing skill}.
\end{enumerate}
\end{document}